\documentclass[conference]{IEEEtran}
\IEEEoverridecommandlockouts
\usepackage{cite}
\usepackage{amsmath,amssymb,amsfonts}
\usepackage{algorithm}
\usepackage{algpseudocode}
\usepackage{graphicx,tabularx}
\usepackage{booktabs}
\usepackage{xcolor}
\usepackage{url}
\usepackage{xurl}
\usepackage[hidelinks]{hyperref}
\hypersetup{pdftitle={Prediction-Powered Corpus Mining: Coverage-Valid Statistics from Scarce Labels},
            pdfauthor={Jing Wang, Jie Shen, Amar Sra, Yiming Luo, Qiaomin Xie, Jeremy C. Weiss}}

\newcommand{\acc}{\textsc{acc}}

\begin{document}

\title{Prediction-Powered Corpus Mining:\\Coverage-Valid Statistics from Scarce Labels}

\newcommand{\authblock}[4]{%
	\begin{tabular}[t]{@{}c@{}}
		{\normalfont\sublargesize #1}\\[0.35ex]
		{\normalfont\normalsize \textit{#2}}\\
		{\normalfont\normalsize #3}\\
		{\normalfont\normalsize #4}
\end{tabular}}

\author{%
	\authblock{Jing Wang}{National Library of Medicine}{Bethesda, MD, USA}{jing.wang20@nih.gov}\hspace{2.2em}%
	\authblock{Jie Shen}{Stevens Institute of Technology}{Hoboken, NJ, USA}{jieshen.sjtu@gmail.com}\hspace{2.2em}%
	\authblock{Amar Sra}{Aurora St. Luke's Medical Center}{Milwaukee, WI, USA}{amar.sra@advocatehealth.org}\\[2.5ex]
	\authblock{Yiming Luo}{Columbia University}{New York, USA}{yl3232@cumc.columbia.edu}\hspace{2.2em}
	\authblock{Qiaomin Xie}{University of Wisconsin--Madison}{Madison, WI, USA}{qiaomin.xie@wisc.edu}\hspace{2.2em}
	\authblock{Jeremy C. Weiss}{National Library of Medicine}{Bethesda, MD, USA}{jeremy.weiss@nih.gov}%
\thanks{This is the author-accepted version of a paper accepted at the 2026 IEEE International Conference on Data Mining (ICDM 2026). Copyright may be transferred without notice, after which this version may no longer be accessible.}%
\thanks{Code: \url{https://github.com/JingWang-RU/ICDM2026_Prediction-Powered-Corpus-Mining-Coverage-Valid-Statistics-from-Scarce-Labels}}%
}

\maketitle

\begin{abstract}
Medical researchers rely heavily on case reports for tracking rare diseases. These documents are the richest resources for applications such as finding early drug side effects, yet manual annotation of free-text reports is too expensive for large-scale statistical analysis. While LLMs can scale this process up, they make imperfect classifications that bias the final count. In this work, we treat LLM annotations as biased pseudo-labels and
apply prediction-powered inference (PPI)~\cite{angelopoulos2023ppi,angelopoulos2023ppipp} to correct the bias. The
resulting label-efficient estimator uses a small set of expert labels ($\sim\!100$
reports) to quantify and remove the LLM bias, returning a corpus-level statistic with a
confidence interval whose coverage is guaranteed under a representativeness assumption. %
To our knowledge, this is the first published-case-report mining pipeline
to combine out-of-sample calibrated LLM pseudo-labels with
prediction-powered corpus-rate estimation.

On two truth-known biomedical benchmarks, nominal $95\%$ PPI intervals
attain $0.91$--$0.96$ empirical coverage and are on average
$15$--$21\%$ narrower than expert-only intervals. Adjusted
Classify-and-Count attains comparable coverage but produces intervals
$2.5$--$3$ times wider, while naive pseudo-label counting has zero
coverage under systematic prediction bias. Targeted stress tests show
that cross-fitting prevents calibration leakage and that representative
expert sampling is necessary for valid correction.
\end{abstract}


\section{Introduction}
\label{sec:intro}

\begin{figure}[!t]
	\centering
	\includegraphics[width=0.78\columnwidth]{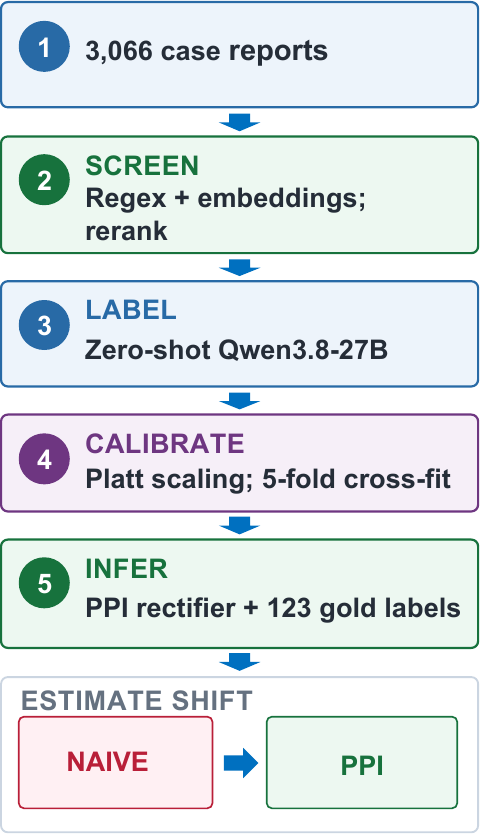}
\caption{Prediction-powered corpus-mining pipeline. An optional
			high-recall screen prioritizes documents for labeling; the primary
			analysis scores the full corpus. The LLM supplies pseudo-labels,
			label-dependent calibration is fit out of sample, and PPI combines the
			corpus predictions with a representative expert-labeled sample to
			estimate a corpus rate and confidence interval.}
	\label{fig:pipe}
\end{figure}

The specialized medical literature grows far faster than clinicians can read it. A physician
asks how often a presentation appears in published case reports; a pharmacovigilance analyst
asks how often a treatment is reported alongside an adverse outcome. Both are questions about corpus-level statistics (prevalence and co-occurrence rates, the targets of
quantification learning), and answering them at scale is a recurring text-mining problem
in which expert labels are scarce (often $\sim\!100$ annotated reports) while LLM
pseudo-labels are abundant but biased.%

Counting LLM predictions, that is, prompting an LLM to label every report and counting the
positives, is statistically unsound. When a labeler's false positives and false negatives are
not equal in number, the statistic is biased and a binomial interval over the predictions is
overconfident and centered at the wrong value. Indeed, on one of our benchmarks the
naive interval never covers the truth, and on the other it does so only by chance
(Sec.~\ref{sec:exp-ppi}). We also note that prior LLM-assisted curation efforts reported point estimates without a coverage guarantee.

In this work, we build on prediction-powered inference (PPI)~\cite{angelopoulos2023ppi}, which yields valid inference when only a
small subset of the data carries expert labels and the rest carries machine predictions: the labeled data are used to estimate and
subtract the predictor's bias, so the interval is valid regardless of predictor quality,
and in the PPI++ variant~\cite{angelopoulos2023ppipp} it is asymptotically never wider than the
labeled-data-only interval. This behavior, improving on expert-only inference when the predictor is
informative and never harming it otherwise, is exactly what a medical corpus-mining tool needs, because the practitioner
cannot verify the annotator in advance on the statistic being estimated.

\paragraph{Contributions}
We adapt PPI to the scarce-label medical regime: calibrated
LLM pseudo-labels, Platt-scaled on a disjoint split on the public benchmarks and $K{=}5$
cross-fitted on the clinical corpus~\cite{zrnic2024crossppi}. Treating LLM extractions as noisy pseudo-labels rather than ground truth
(Fig.~\ref{fig:pipe}, Alg.~\ref{alg:pipe}), we make three contributions.
\begin{itemize}
	\item \textbf{Coverage-valid, label-efficient corpus estimation}
	(Sec.~\ref{sec:method}): We combine calibrated, cross-fitted LLM
	pseudo-labels with PPI~\cite{angelopoulos2023ppi,angelopoulos2023ppipp}
	to estimate corpus-level quantities and confidence intervals from
	approximately $100$ expert labels. Cross-fitting prevents a gold label
	from calibrating the pseudo-label it later corrects, while an explicit
	diagnostic flags detectable violations of PPI's representativeness
	condition.
	
	\item \textbf{Empirical validation of coverage and efficiency}
	(Secs.~\ref{sec:exp-ppi} and~\ref{sec:exp-clincov}): Across two public
	benchmarks, $95\%$ PPI intervals attain $0.91$--$0.96$ empirical
	coverage and are on average $15\%$ (HoC) and $21\%$ (ADE) narrower than gold-only
	intervals; with gold subsets drawn representatively from the physician labels,
	coverage is $0.92$--$0.96$ for all eight LLM labelers evaluated. Naive LLM counting has $0.00$ coverage
	on the biased benchmark and degrades with clinical-labeler bias,
	whereas Adjusted Classify-and-Count~\cite{forman2008quantifying}
	achieves coverage but produces intervals $2.5$--$3$ times wider.
	Results are robust to pseudo-label form, power tuning, calibration,
	and screening (Sec.~\ref{sec:exp-robust}).
	
	\item \textbf{Leakage-controlled treatment-outcome mining}
	(Sec.~\ref{sec:exp-assoc}): We pair each stratum-specific co-occurrence
	rate with a Wilson interval and control the false discovery rate using the
	Benjamini--Hochberg procedure. We show that a leakage-prone stratification
	yields $5$ apparent discoveries while a leakage-controlled analysis yields
	none, and we make explicit where the guarantee stops.%
\end{itemize}
\section{Related Work}
\label{sec:related}

The problem, turning a large noisy corpus and a few hundred gold labels into a corpus statistic with a valid confidence interval, sits between several lines of work, none of which solves it alone.

\paragraph{Biomedical text mining and information extraction}
Transformer encoders such as BERT~\cite{devlin2019bert} and BioBERT~\cite{lee2020biobert} are standard backbones for entity and relation extraction over PubMed-scale corpora, and recent systems extract event timelines from case reports~\cite{wang2025large} and assemble large textual corpora from PMC~\cite{ncbi_pmc_aws}. These are typically evaluated on the same corpus that supplies their labels and report point estimates without quantifying how extraction error propagates to corpus-level statistics. We instead treat extractions as noisy pseudo-labels and produce rate estimates with valid confidence intervals from $\sim\!100$ gold labels.

\paragraph{Weak supervision and LLM pseudo-labeling}
A dominant paradigm for label-scarce text mining generates abundant noisy labels---via programmatic weak supervision such as Snorkel~\cite{ratner2017snorkel} or instruction-tuned LLMs~\cite{yang2025qwen3}---to train a downstream classifier~\cite{singhal2023medpalm,wornow2023ehr}, with active selection further reducing annotation cost~\cite{wang2025active}. Snorkel denoises labeling functions but emits \emph{point} labels, not calibrated intervals. The recurring danger is circularity: when labeler and consumer are the same model, classifier error (e.g.\ $\sim$70\% precision) silently biases every count. We make this step auditable, reporting honest precision/recall and absorb pseudo-label error into interval width under a stated representativeness assumption, rather than trusting individual pseudo-labels.

\paragraph{Calibration and label-efficient uncertainty quantification}
Platt scaling~\cite{platt1999probabilistic} is a standard post-hoc calibrator, and prediction-powered inference (PPI)~\cite{angelopoulos2023ppi} gives confidence intervals combining a small gold set with many machine predictions, retaining coverage \emph{when the gold subset is representative of the pool}. Efficiency variants include power tuning (PPI++)~\cite{angelopoulos2023ppipp}, which we adopt, and cross-prediction~\cite{zrnic2024crossppi}, valid when the predictor is fit on the labeled data. These are rarely integrated into an end-to-end text-mining system, and prior LLM-assisted curation reports statistics with no coverage guarantee.

\paragraph{Quantification learning}
Estimating a class proportion from an imperfect classifier is the quantification problem~\cite{gonzalez2017review}: classify-and-count is the biased tally we critique, and Adjusted Classify-and-Count~\cite{forman2008quantifying} and the EM-based Saerens correction~\cite{saerens2002adjusting} debias the \emph{point} estimate under prior-probability shift but, in classical form, yield no coverage-valid interval. We use ACC as a baseline and position PPI as the estimator that additionally delivers a valid interval.

\paragraph{Clinical QA and retrieval-augmented systems}
Question-answering systems over biomedical text such as PubMedQA~\cite{jin2019pubmedqa} and MedQA~\cite{jin2021medqa}, retrieval-augmented generation~\cite{lewis2020rag,xiong2024medrag}, graph context~\cite{edge2024graphrag}, and knowledge-grounded reasoning~\cite{yasunaga2021qagnn,ke2023causallm}, answer \emph{individual} questions scored by per-question accuracy, and are prone to retrieval leakage. Our task differs in kind: we estimate \emph{corpus-level} statistics with intervals, so retrieval serves candidate generation for a set-level estimator, not answer lookup.

\paragraph{Association vs.\ causation.}
Formal hierarchies separate observational, interventional, and counterfactual quantities~\cite{pearl2009causality,bareinboim2022pearl}, and benchmarks such as CLADDER~\cite{jin2023cladder} test causal reasoning over synthetic models. Rigorous effect estimation requires identification and estimators (propensity scores~\cite{rosenbaum1983central}, AIPW~\cite{robins1994estimation}, double machine learning~\cite{chernozhukov2018double}, representation-based models~\cite{shalit2017estimating,louizos2017causal}) that raw co-occurrence counts do not satisfy. We aim to restrict treatment--outcome mining to the associational level, with a leakage diagnostic that flags spurious pairs, and invoke the causal hierarchy only to delimit what we do not claim.

\paragraph{Inference with machine-generated labels}
PPI combines abundant machine predictions with a smaller gold-standard
sample to construct valid and potentially more efficient confidence
intervals~\cite{angelopoulos2023ppi}, while PPI++ adaptively weights the
predictions according to their inferential usefulness
~\cite{angelopoulos2023ppipp}. Cross-PPI permits the predictive model or
calibrator to be learned from the labeled sample through out-of-fold
prediction~\cite{zrnic2024crossppi}. Related NLP applications use PPI for
RAG evaluation and multinomial inference from free-text narratives
~\cite{saadfalcon2024ares,fan2024narratives}. Design-Based Supervised
Learning provides a complementary design-based correction for imperfect
LLM annotations~\cite{egami2024dsl}; recent benchmarking shows that its
finite-sample efficiency relative to PPI is dataset-dependent
~\cite{depieuchon2025benchmarking}. Our focus is binary corpus-rate
estimation in biomedical text, with out-of-sample calibration and an
explicit representative-sampling deployment protocol.

\section{Problem Formulation}
\label{sec:problem}

\subsection{Notation}
Let $X\in\mathcal{X}$ denote an instance that can be labeled; here,
$X$ is a case report or, when appropriate, a sentence. Let
$Y\in\{0,1\}$ denote its expert label, and let
$(X,Y)\sim\mathbb{P}$. We observe a large unlabeled sample and a much
smaller expert-labeled sample,
\begin{equation}
	\mathcal{U}
	=
	\{\widetilde X_i\}_{i=1}^{N},
	\qquad
	\mathcal{L}
	=
	\{(X_j,Y_j)\}_{j=1}^{n},
	\qquad n\ll N,
	\label{eq:data}
\end{equation}
where
$\widetilde X_i\stackrel{\mathrm{iid}}{\sim}\mathbb{P}_X$ and
$(X_j,Y_j)\stackrel{\mathrm{iid}}{\sim}\mathbb{P}$. That is, the labeled
and unlabeled samples are drawn from the same target
population. Let $f:\mathcal{X}\to[0,1]$ be a fixed or appropriately
cross-fitted predictor that provides a pseudo-label for every instance.

For each binary extraction task, the target is the population positive
rate
\begin{equation}
	\theta^\star
	=
	\mathbb{E}_{\mathbb{P}}[Y]
	\in[0,1].
	\label{eq:target}
\end{equation}
Depending on the definition of $Y$, this quantity may represent the
prevalence of Long COVID or a prespecified treatment--outcome
co-occurrence rate. Only the observations in $\mathcal{L}$ have
expert labels.

\subsection{Naive approach}
A naive estimator averages the pseudo-labels over the unlabeled sample,
\begin{equation}
	\widehat\theta_{\mathrm{naive}}
	=
	\frac{1}{N}
	\sum_{i=1}^{N}f(\widetilde X_i).
	\label{eq:naive}
\end{equation}
Define the mean prediction bias as
\begin{equation}
	b_f
	=
	\mathbb{E}\!\left[f(X)-Y\right].
	\label{eq:bias}
\end{equation}
For a fixed predictor and under the sampling assumptions above,
\begin{equation}
	\mathbb{E}
	\!\left[\widehat\theta_{\mathrm{naive}}\right]
	=
	\mathbb{E}[f(X)]
	=
	\theta^\star+b_f.
\end{equation}
Thus, the naive estimator targets $\mathbb{E}[f(X)]$, rather than
$\theta^\star$, whenever $b_f\neq0$. Although a sampling interval
around $\widehat\theta_{\mathrm{naive}}$ may shrink at rate
$N^{-1/2}$, it remains centered at the wrong quantity. In particular,
any shrinking interval centered at
$\widehat\theta_{\mathrm{naive}}$ has asymptotic coverage zero for
$\theta^\star$ when $b_f$ is fixed and nonzero.

\subsection{Our approach}
We seek an estimator $\widehat\theta$ and confidence interval
$\mathrm{CI}_{1-\alpha}$ satisfying
\begin{equation}
	\liminf_{n,N\rightarrow\infty}
	\mathbb{P}
	\!\left(
	\theta^\star\in\mathrm{CI}_{1-\alpha}
	\right)
	\ge 1-\alpha,
	\label{eq:coverage}
\end{equation}
under the stated sampling and regularity conditions, while using as few
expert labels as possible. Naive pseudo-label averaging provides no such
coverage guarantee.

\section{Method}
\label{sec:method}

\paragraph{Overview}
Our procedure takes as input a large unlabeled sample $\mathcal{U}$, a much
smaller expert-labeled sample $\mathcal{L}$ with $n\ll N$, and a black-box
LLM-based score function. Under the sampling and regularity conditions stated
below, it returns a point estimate $\hat\theta$ of
$\theta^\star=\mathbb{E}[Y]$ together with an asymptotically valid
confidence interval at level $1-\alpha$.

The procedure (Alg.~\ref{alg:pipe}) combines four components: a high-recall
candidate screen, an LLM labeler, an out-of-sample Platt calibration map,
and a prediction-powered estimator that pools abundant pseudo-labels
with scarce expert labels. Candidate generation follows a standard
retrieve-then-classify pipeline (Sec.~\ref{sec:ie-pipeline}). Our
inferential procedure uses cross-fitted calibration and
prediction-powered rectification (Sec.~\ref{sec:ppi}).

\subsection{Candidate generation and LLM labeling}
\label{sec:ie-pipeline}

Recovering a target class from a heterogeneous corpus is a standard
retrieve-then-classify problem. We use a permissive regex--embedding
screen, followed by a neural reranker and an LLM labeler. The screen is
designed to reduce labeling effort rather than to define the
estimand.

Let $\mathcal{R}$ be a disjunction of surface-form cues and define
\begin{equation}
	\mathcal{C}_{\mathcal{R}}
	=
	\left\{
	x\in\mathcal{U}:
	\exists\rho\in\mathcal{R}
	\text{ such that }\rho\text{ matches }x
	\right\}.
\end{equation}
A pre-trained encoder~\cite{zhang2025qwen3emb} assigns each document the
cosine-similarity score
\begin{equation}
	s(x)
	=
	\cos\!\left(
	\textsf{emb}(x),
	\textsf{emb}(q)
	\right),
\end{equation}
where $q$ is a prototype description of the target class. At threshold
$\tau$, the candidate set is
\begin{equation}
	\mathcal{S}_{\tau}
	=
	\mathcal{C}_{\mathcal{R}}
	\cup
	\left\{
	x\in\mathcal{U}:s(x)\ge\tau
	\right\}.
\end{equation}
Thus, neither retrieval component can remove a document retained by the
other.

We choose the largest threshold attaining a prespecified recall target
$r^\star$ on retrieval-development labels,
\begin{equation}
	\tau
	=
	\max
	\left\{
	t:
	\widehat{\operatorname{Recall}}_{\mathrm{dev}}
	\!\left(\mathcal{S}_{t}\right)
	\ge r^\star
	\right\},
	\qquad r^\star=1.
	\label{eq:screen-threshold}
\end{equation}
A cross-encoder reranker~\cite{zhang2025qwen3emb} then orders the retained
documents for labeling. When retrieval performance is reported as an
out-of-sample quantity, threshold selection and evaluation use disjoint
labels; otherwise, the observed recall is treated only as an in-sample
operating-point diagnostic.

In the primary analysis, the LLM labeler scores every document in
$\mathcal{U}$. Consequently, the candidate screen does not enter
$\hat\theta$ or its confidence interval. It quantifies the potential
reduction in labeling effort when full-corpus scoring is impractical.
The effect of imposing the screen is examined separately in
Sec.~\ref{sec:exp-robust}.

\paragraph{Raw LLM score and Platt calibration}
Let $\ell_{\mathrm{yes}}(x)$ and $\ell_{\mathrm{no}}(x)$ denote the
LLM logits assigned to the prespecified positive and negative label
tokens. We define the raw positive-class score as
\begin{equation}
	p_{\mathrm{raw}}(x)
	=
	\frac{\exp\{\ell_{\mathrm{yes}}(x)\}}
	{
		\exp\{\ell_{\mathrm{yes}}(x)\}
		+
		\exp\{\ell_{\mathrm{no}}(x)\}
	}.
	\label{eq:raw-score}
\end{equation}
Before applying the logit transform, we clip the score to
\begin{equation}
	p_{\varepsilon}(x)
	=
	\min
	\left\{
	1-\varepsilon,
	\max\{\varepsilon,p_{\mathrm{raw}}(x)\}
	\right\}.
\end{equation}

We then apply two-parameter logistic recalibration, equivalently Platt
scaling of the raw log-odds,
\begin{equation}
	\begin{split}
		f_{a,c}(x)
		&=
		\sigma
		\left(
		a\,\operatorname{logit}p_{\varepsilon}(x)+c
		\right), \\
		\qquad
		\sigma(z)&=\frac{1}{1+\exp(-z)}.
	\end{split}
	\label{eq:platt}
\end{equation}
Given a calibration set $\mathcal{A}$, the parameters are estimated by
binomial maximum likelihood,
\begin{equation}
	\begin{split}
		(\hat a,\hat c)
&= \arg\min_{a,c} - \sum_{j\in\mathcal{A}} \biggl[ y_j\log f_{a,c}(x_j) \\
&\quad + (1-y_j)\log\left\{1-f_{a,c}(x_j)\right\} \biggr]. 	\end{split}
	\label{eq:platt-fit}
\end{equation}
The calibrated pseudo-label is
$f(x)=f_{\hat a,\hat c}(x)$. Calibration can improve the alignment and
efficiency of the pseudo-labels, but PPI validity does not require
$f$ itself to be calibrated or unbiased. We write $\operatorname{PlattFit}(p;\mathcal A)$ for the function
$x\mapsto f_{\widehat a,\widehat c}(x)$, where
$(\widehat a,\widehat c)$ are estimated from the labeled calibration set
$\mathcal A$ by Eq.~\eqref{eq:platt-fit}; clipping to
$[\varepsilon,1-\varepsilon]$ is included in the operator.

\paragraph{Cross-fitted calibration}
When the calibration set is independent of the labels used by the PPI
rectifier, the fitted predictor can be seen as fixed for subsequent
inference. On the public benchmarks, we fit
the calibrator on a held-out split.

For Long COVID, the only expert labels are the $n=123$ gold examples.
To prevent a label from calibrating the pseudo-label used for its own
rectification, we use $K=5$ cross-fitting~\cite{zrnic2024crossppi}. Let
$I_1,\ldots,I_K$ partition the labeled indices, with folds assigned at
the report level. For each fold $k$, we fit Platt parameters
$(\hat a^{(-k)},\hat c^{(-k)})$ using the labels outside $I_k$ and define
\begin{equation}
	f^{(-k)}(x)
	=
	\sigma
	\left(
	\hat a^{(-k)}
	\operatorname{logit}p_{\varepsilon}(x)
	+
	\hat c^{(-k)}
	\right).
	\label{eq:fold-calibrator}
\end{equation}
For each labeled document $j\in I_k$, the rectifier uses the out-of-fold
prediction $f^{(-k)}(x_j)$. Each unlabeled document receives the
fold-averaged prediction
\begin{equation}
	f_{\mathrm{cf}}(\widetilde x_i)
	=
	\frac{1}{K}
	\sum_{k=1}^{K}
	f^{(-k)}(\widetilde x_i).
	\label{eq:pool-crossfit}
\end{equation}
Thus, no gold document's own label is used to fit the calibration map
that produces its rectifier prediction, while all $123$ gold labels
contribute out-of-fold residuals. We  report a hard-label variant based on a prespecified
decision rule,
\begin{equation}
	h(x)
	=
	\mathbf{1}
	\left\{
	p_{\mathrm{raw}}(x)\ge t_0
	\right\}.
\end{equation}
This variant requires no calibration labels and therefore no calibration
cross-fitting, provided that the model, prompt, and threshold $t_0$ were
fixed independently of $\mathcal{L}$. The expert labels are still used
by the PPI rectifier.

\subsection{Prediction-powered estimation}
\label{sec:ppi}

First consider a predictor $f$ fitted independently of the labels used
for rectification. The prediction-powered estimator~\cite{angelopoulos2023ppi} is
\begin{equation}
	\hat\theta_{\mathrm{PPI}}
	=
	\underbrace{
		\frac{1}{N}
		\sum_{i=1}^{N}
		f(\widetilde x_i)
	}_{\text{pseudo-label mean}}
	+
	\underbrace{
		\frac{1}{n}
		\sum_{j=1}^{n}
		\left\{
		y_j-f(x_j)
		\right\}
	}_{\text{mean rectification term}}.
	\label{eq:ppi}
\end{equation}
The first term estimates $\mathbb{E}[f(X)]$ using the large unlabeled
sample. The second estimates the mean prediction error
$\mathbb{E}[Y-f(X)]$ using the expert labels. Under the common-distribution
assumption stated below,
\begin{equation}
	\mathbb{E}
	\left[
	\hat\theta_{\mathrm{PPI}}
	\right]
	=
	\mathbb{E}[f(X)]
	+
	\mathbb{E}[Y-f(X)]
	=
	\theta^\star.
\end{equation}

When Platt calibration is learned through the $K$ folds, we instead use
the Cross-PPI estimator
\begin{equation}
	\hat\theta_{\mathrm{CPPI}}
	=
	\frac{1}{N}
	\sum_{i=1}^{N}
	f_{\mathrm{cf}}(\widetilde x_i)
	+
	\frac{1}{n}
	\sum_{k=1}^{K}
	\sum_{j\in I_k}
	\left\{
	y_j-f^{(-k)}(x_j)
	\right\}.
	\label{eq:cross-ppi}
\end{equation}
Its confidence interval uses the Cross-PPI variance calculation, which
accounts for the fact that the fold-specific calibration maps are
learned from overlapping subsets of the labeled data~\cite{zrnic2024crossppi}. For either construction, the interval is based on the appropriate
asymptotic variance estimate,
\begin{equation}
	\mathrm{CI}_{1-\alpha}
	=
	\left[
	\hat\theta
	\pm
	z_{1-\alpha/2}
	\sqrt{\widehat{\operatorname{Var}}(\hat\theta)}
	\right]
	\cap[0,1].
	\label{eq:ppi-ci}
\end{equation}
Prediction quality primarily determines efficiency. Informative
predictions reduce the residual variance and can substantially narrow
the interval. In contrast, basic PPI with an uninformative predictor can
be less efficient than the expert-only estimator, motivating power
tuning.

\paragraph{Power tuning}
For a predictor fitted independently of the rectifier labels,
PPI++~\cite{angelopoulos2023ppipp} introduces a weight
$\lambda\in[0,1]$,
\begin{equation}
	\hat\theta_{\lambda}
	=
	\frac{1}{n}
	\sum_{j=1}^{n}y_j
	+
	\lambda
	\left(
	\frac{1}{N}
	\sum_{i=1}^{N}f(\widetilde x_i)
	-
	\frac{1}{n}
	\sum_{j=1}^{n}f(x_j)
	\right).
	\label{eq:ppipp}
\end{equation}
This recovers the expert-only estimator at $\lambda=0$ and the basic PPI
estimator~\eqref{eq:ppi} at $\lambda=1$. For any fixed $\lambda$, $\hat\theta_{\lambda}$ is unbiased under the common-distribution assumption. We estimate the
variance-minimizing weight by
\begin{equation}
	\hat\lambda
	=
	\arg\min_{\lambda\in[0,1]}
	\widehat{\operatorname{Var}}
	\left(
	\hat\theta_{\lambda}
	\right).
	\label{eq:lambda-fit}
\end{equation}
Under the
PPI++ regularity conditions, the resulting estimator is asymptotically
no less efficient than the expert-only estimator because $\lambda=0$
remains available. %

In analyses where calibration is learned from the rectifier labels by
cross-fitting, we use Cross-PPI with $\lambda=1$. Note that applying a
data-adaptive $\hat\lambda$ to cross-fitted predictions requires a
variance calculation that accounts jointly for cross-fitting and power
tuning.

\paragraph{Validity and scope condition}
For standard PPI and PPI++, we assume that
\begin{equation}
	(X_j,Y_j)
	\stackrel{\mathrm{iid}}{\sim}\mathbb{P},
	\qquad
	\widetilde X_i
	\stackrel{\mathrm{iid}}{\sim}\mathbb{P}_X,
\end{equation}
that the labeled and unlabeled samples are independent, and that the
predictor is fixed independently of the rectifier labels. For
cross-fitted calibration, we instead invoke the Cross-PPI assumptions,
including the required regularity and prediction-stability conditions~\cite{zrnic2024crossppi}. Under these assumptions, the intervals have
asymptotically nominal coverage. 

To describe a possible mismatch, let $\mathbb{P}_{\mathrm{L}}$ denote the
distribution represented by the labeled data and
$\mathbb{P}_{\mathrm{T}}$ the target-corpus distribution. For a fixed
weight $\lambda$, a sufficient mean-transportability condition is
\begin{equation}
	\mathbb{E}_{\mathbb{P}_{\mathrm{L}}}
	\left[
	Y-\lambda f(X)
	\right]
	=
	\mathbb{E}_{\mathbb{P}_{\mathrm{T}}}
	\left[
	Y-\lambda f(X)
	\right].
	\label{eq:transport}
\end{equation}
Note that representative sampling from the target population implies
\eqref{eq:transport}, but the condition cannot be verified directly
because $Y$ is unobserved for the unlabeled corpus. We therefore report the observable score difference
\begin{equation}
	\Delta_f
	=
	\frac{1}{N}
	\sum_{i=1}^{N}f(\widetilde x_i)
	-
	\frac{1}{n}
	\sum_{j=1}^{n}f(x_j)
	\label{eq:score-shift}
\end{equation}
as a \emph{score-shift diagnostic}. With cross-fitted calibration, the
first mean uses $f_{\mathrm{cf}}$ and each labeled observation uses its
out-of-fold prediction. A large value flags an observable discrepancy
between the labeled and unlabeled score distributions. %

On the public benchmarks, representative labeled samples are generated
by random sampling, allowing empirical coverage to be evaluated. For
the curated clinical gold set, the PPI interval is interpreted as valid
conditional on the transportability condition~\eqref{eq:transport}.

\begin{algorithm}[t]
	\caption{Prediction-powered corpus estimation}
	\label{alg:pipe}
	\begin{algorithmic}[1]
		\Require pool $\mathcal{U}$, gold set $\mathcal{L}$, raw LLM score $p$,
		prototype $q$, cues $\mathcal{R}$, recall target $r^\star$,
		folds $K$, level $\alpha$
		\Ensure estimate $\hat\theta$, interval $\mathrm{CI}_{1-\alpha}$,
		and score-shift diagnostic $\hat\Delta_f$
		\State choose $\tau$ on retrieval-development labels to attain recall
		$r^\star$
		\State $\mathcal{U}'\gets
		\{x\in\mathcal{U}:s(x)\ge\tau
		\lor \exists\rho\in\mathcal{R},\,\rho\text{ matches }x\}$
		\State rerank $\mathcal{U}'$
		\Comment{prioritization only}
		\State evaluate $p(x)$ on every document in $\mathcal{U}$ and
		$\mathcal{L}$
		\Comment{screen excluded from estimator}
		
		\If{an independent calibration set $\mathcal{A}$ is available}
		\State $f\gets\operatorname{PlattFit}(p;\mathcal{A})$
		\State $u_i\gets f(x_i)$ for $x_i\in\mathcal{U}$;
		$\ell_j\gets f(x_j)$ for $(x_j,y_j)\in\mathcal{L}$
		\State $(\hat\theta,\mathrm{CI}_{1-\alpha})
		\gets\operatorname{PPI++}
		(\{(y_j,\ell_j)\}_{j=1}^{n},
		\{u_i\}_{i=1}^{N};\alpha)$
		\Comment{estimates $\hat\lambda$}
		\Else
		\State partition $\mathcal{L}$ into report-level folds
		$I_1,\ldots,I_K$
		\For{$k=1,\ldots,K$}
		\State $f^{(-k)}
		\gets\operatorname{PlattFit}
		(p;\mathcal{L}\setminus I_k)$
		\EndFor
		\State $\ell_j\gets f^{(-k(j))}(x_j)$
		\Comment{out-of-fold gold prediction}
		\State $u_{ik}\gets f^{(-k)}(x_i)$,
		\quad $u_i\gets K^{-1}\sum_{k=1}^{K}u_{ik}$
		\State $(\hat\theta,\mathrm{CI}_{1-\alpha})
		\gets\operatorname{CrossPPI}
		(\{(y_j,\ell_j)\}_{j=1}^{n},
		\{u_{ik}\}_{i,k};\alpha)$
		\Comment{$\lambda=1$}
		\EndIf
		
		\State $\displaystyle
		\hat\Delta_f\gets
		\frac{1}{N}\sum_{i=1}^{N}u_i
		-
		\frac{1}{n}\sum_{j=1}^{n}\ell_j$
		\Comment{score-shift diagnostic}
		\State \Return $\hat\theta$, $\mathrm{CI}_{1-\alpha}$,
		$\hat\Delta_f$
	\end{algorithmic}
\end{algorithm}
\begin{figure*}[t]
	\centering
	\includegraphics[width=0.62\textwidth]{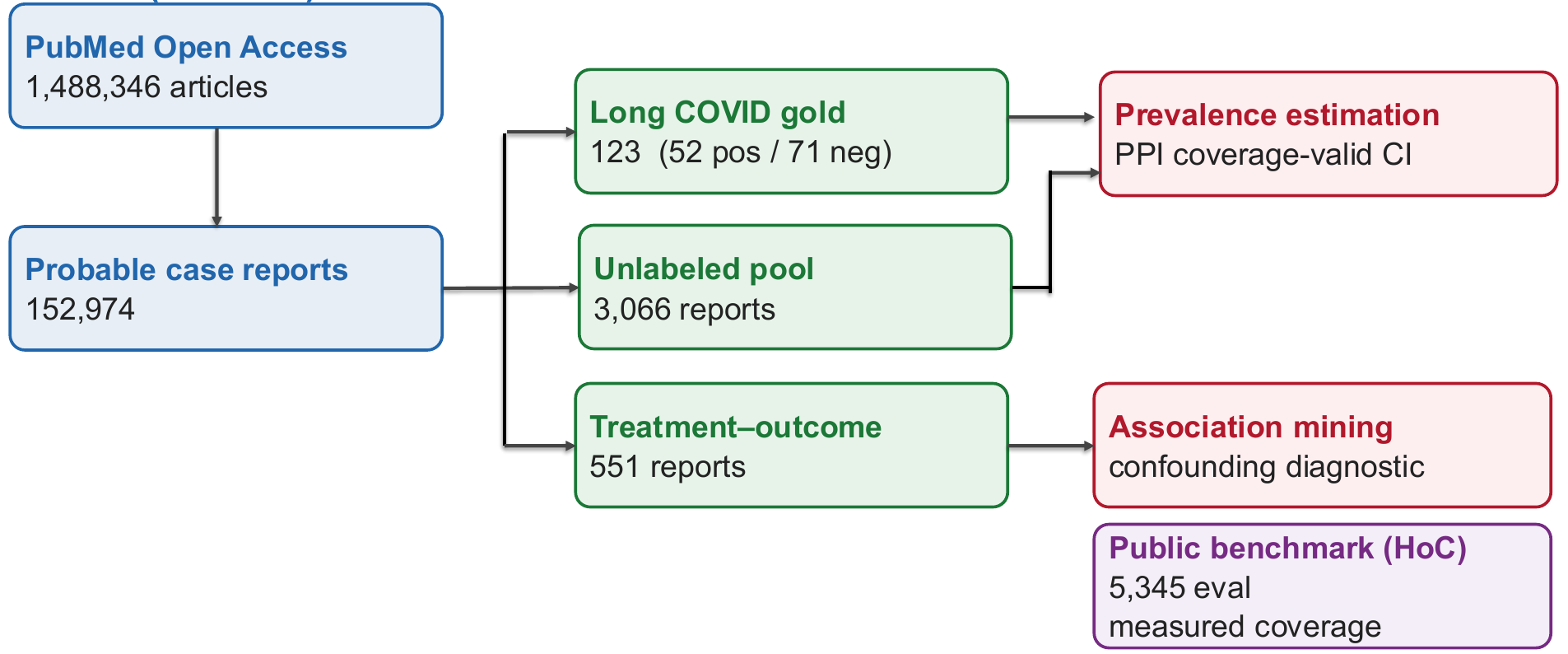}
	\caption{Corpus and tasks. From the PubMed Open Access corpus ($1{,}488{,}346$ articles;
		$152{,}974$ probable case reports~\cite{wang2025large}) we derive the Long COVID
		ground-truth set ($n{=}123$), the unlabeled pool ($3{,}066$), and the treatment--outcome
		subset ($551$).}
	\label{fig:dataset}
\end{figure*}
\begin{figure*}[t]
	\centering
	\includegraphics[width=.85\textwidth]{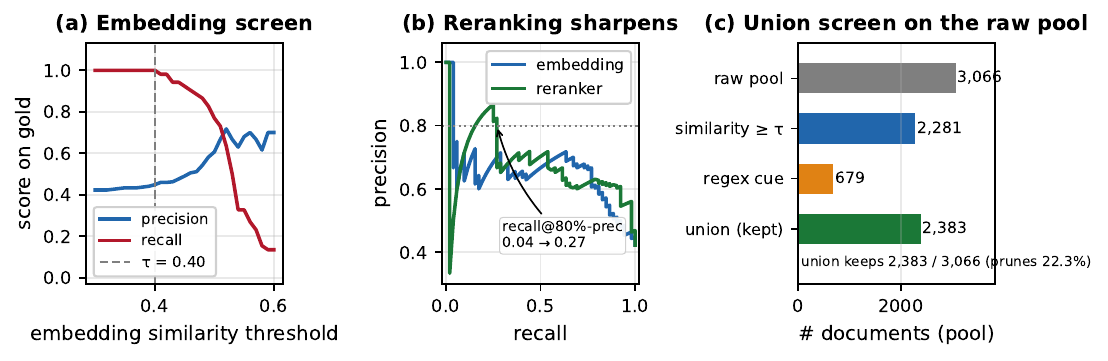}
	\caption{Stage~1 (candidate generation), Long COVID gold. (a)~Embedding-retrieval precision
		and recall versus similarity threshold; the fixed operating point ($\tau{=}0.40$) retains
		every gold positive by construction on $\mathcal{L}$. (b)~Reranking sharpens the
		ranking (AUPRC $0.655{\to}0.679$; recall at $80\%$ precision $0.04{\to}0.27$). (c)~The
		screen is a union on the raw pool, not a funnel: embedding keeps $2{,}281$ of
		$3{,}066$, regex cues $679$, the union $2{,}383$.}
	\label{fig:retrieval}
\end{figure*}

\section{Experiments}
\label{sec:exp}

\subsection{Datasets and protocol}

\paragraph{Long COVID case reports (clinical corpus)}
Fig.~\ref{fig:dataset} summarizes how the corpora and tasks relate.
Our clinical samples are drawn from the PubMed Open Access corpus; of its $1{,}488{,}346$
articles, $152{,}974$ are probable case reports~\cite{wang2025large}, the source of every
clinical split. The \emph{ground-truth set} consists of $123$
physician-curated case reports labeled yes/no for Long COVID ($52$ positive / $71$ negative),
with fixed $5$-fold cross-validation splits used for every classification metric and for
cross-fitting. The \emph{unlabeled pool} is
$3{,}066$ full-text COVID-related case reports (the raw pool to which the
Sec.~\ref{sec:exp-retrieval} screen is applied), disjoint from the ground-truth set ($0/123$
overlap), on which corpus statistics are estimated. The \emph{treatment--outcome subset} is $551$ case reports carrying structured
(treatment, outcome) extractions, used for association mining (Sec.~\ref{sec:exp-assoc}).

\paragraph{Public truth-known benchmarks}
To measure coverage where the truth is known, we use two sentence-level biomedical
corpora with different prevalence and classifier-error profiles. In Hallmarks of Cancer (HoC)~\cite{baker2016hoc}, a sentence is positive if it carries a specific
(non-generic) hallmark (prevalence $0.254$); the classifier is trained on the official train split
($12{,}119$ sentences) and the population is the validation and test splits ($N{=}5{,}345$).
In the ADE corpus v2~\cite{gurulingappa2012development} ($23{,}516$
sentences from case reports), a sentence is positive if it reports an adverse drug event; we de-duplicate the public split and keep the population disjoint from
training ($15{,}919$ train, $N{=}4{,}977$, prevalence $0.159$). On both, the predictor is a TF-IDF logistic regression fit on $80\%$ of the train split, with
Platt scaling on the remaining $20\%$.%

\subsection{Pseudo-label quality and calibration}
\label{sec:exp-class}
\begin{figure*}[t]
	\centering
	\includegraphics[width=0.85\textwidth]{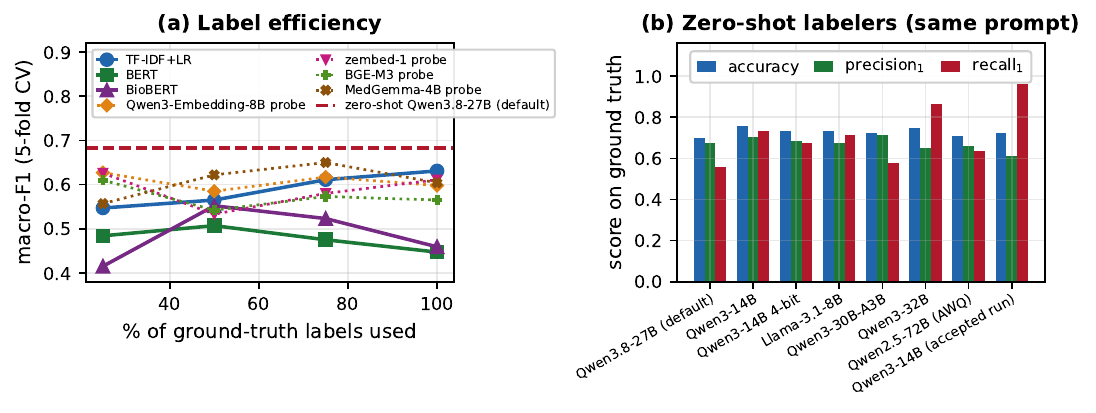}
	\caption{Classification on the Long COVID ground truth ($5$-fold CV, pooled
		out-of-fold). (a)~Label efficiency; (b)~zero-shot labelers under the same prompt.
		\textbf{The panels report different statistics and are not directly comparable}: (a)~is
		macro-F1, averaging both classes, (b)~positive-class precision and recall. The default
		labeler scores $0.611$ positive-class and $0.755$ negative-class F1, hence macro-F1
		$0.683$ --- above every supervised baseline in (a), yet lowest in (b), where it is ranked
		against other labelers. Bands in (a) are $95\%$ CIs over $R{=}15$ seeded fine-tuning runs
		(BERT, BioBERT) or $D{=}200$ nested subsample draws (deterministic models, whose bands
		therefore vanish at $100\%$); dots are individual repeats, grey a class-rate-matched
		random predictor. Seed s.d.\ ($0.037$--$0.053$) exceeds any budget effect: neither
		encoder shows a detectable trend ($t_{14}{\le}1.65$).}
	\label{fig:e1}
\end{figure*}

Table~\ref{tab:e1} reports $5$-fold cross-validated classification on the Long COVID ground truth. At this label scale
($n{\approx}98$ training documents per fold, each $\sim\!15$k characters), fine-tuned encoders
barely learn: BERT and BioBERT reading a $512$-token keyword-salient window are at chance level
(AUROC $0.53$ and $0.46$) despite a one-cycle schedule and a learning-rate/epoch sweep. To
separate ``fails at the task'' from ``shown less input,'' we also fine-tune both encoders on
all $512$-token chunks of every training document ($7.3$ chunks per report for BERT and $7.6$ for BioBERT on average)
and mean-pool the chunk scores at test time, giving them the same full-document view the LLM
sees. Accuracy rises only to $0.60$ (BERT; AUROC $0.60$) and $0.58$ (BioBERT; AUROC $0.66$),
still below the bag-of-words TF-IDF baseline. %
The zero-shot LLM is best overall
(macro-F1 $0.683$, AUROC $0.828$), with
positive-class precision $0.67$ and recall $0.56$. %
 Linear probes (logistic regression with $C{=}1$) on frozen full-document embeddings from Qwen3-Embedding-8B~\cite{zhang2025qwen3emb}, zembed-1~\cite{zeroentropy2026zembed1}, BGE-M3~\cite{chen2024m3embedding}, and MedGemma-4B~\cite{sellergren2025medgemma} reach macro-F1 $0.572$--$0.617$ (Table~\ref{tab:e1}) and remain below the zero-shot labeler ($0.683$). Fig.~\ref{fig:e1}(a) shows the label-efficiency curves: no supervised model, fine-tuned or probed, catches the zero-shot LLM within the available label budget. We therefore adopt the zero-shot LLM as the weak labeler and absorb its error
into PPI uncertainty rather than trusting individual pseudo-labels.

We also evaluate labelers with different precision–recall profiles. Fig.~\ref{fig:e1}(b) compares every
zero-shot labeler under the same prompt: the default Qwen3.8-27B, bf16 and 4-bit Qwen3-14B, Llama-3.1-8B, Qwen3-30B-A3B, Qwen3-32B~\cite{yang2025qwen3}, Qwen2.5-72B (AWQ)~\cite{qwen2025qwen25}. Accuracy stays in a narrow
band ($0.699$--$0.756$), all above the supervised encoders, while the error
profile swings from precision-heavy (Qwen3-30B-A3B, precision $0.71$ and recall $0.58$) to recall-heavy
(precision $0.61$ and recall $0.96$). These error profiles affect the size of the rectification and the attainable
efficiency gain; under representative sampling, PPI estimates the corresponding
mean error from the gold subset (Sec.~\ref{sec:exp-clincov}). We adopt
Qwen3.8-27B as the default labeler (precision $0.67$, recall $0.56$). Its continuous score has the highest AUROC among the evaluated labelers;
the score itself is passed to calibration and PPI.

\begin{table}[t]
	\caption{Classification on the Long COVID ground truth ($5$-fold cross-validation, $n{=}123$).}%
	\label{tab:e1}
	\centering\footnotesize
	\setlength{\tabcolsep}{3pt}
	\begin{tabular}{lccccc}
		\toprule
		Model & Acc & macro-F1 & Prec$_1$ & Rec$_1$ & AUROC \\
		\midrule
		TF-IDF~\cite{salton1988term} & 0.667 & 0.635 & 0.657 & 0.442 & 0.663 \\
		BERT~\cite{devlin2019bert} & 0.537 & 0.521 & 0.449 & 0.423 & 0.529 \\
		BioBERT~\cite{lee2020biobert} & 0.528 & 0.508 & 0.435 & 0.385 & 0.460 \\
		BERT, full doc & 0.602 & 0.602 & 0.522 & 0.692 & 0.604 \\
		BioBERT, full doc & 0.577 & 0.565 & 0.500 & 0.481 & 0.658 \\
		\midrule
		Qwen3-Embedding-8B probe & 0.626 & 0.612 & 0.562 & 0.519 & 0.727 \\
		zembed-1 probe & 0.626 & 0.617 & 0.558 & 0.558 & 0.714 \\
		BGE-M3 probe & 0.585 & 0.572 & 0.510 & 0.481 & 0.620 \\
		MedGemma-4B probe & 0.618 & 0.608 & 0.549 & 0.538 & 0.711 \\
		\midrule
		Qwen3.8-27B, 0-shot~\cite{yang2025qwen3} & 0.699 & 0.683 & 0.674 & 0.558 & 0.828 \\
		\bottomrule
	\end{tabular}
\end{table}

\subsection{Main result: coverage and interval efficiency}
\label{sec:exp-ppi}
\begin{figure*}[t]
	\centering
	\includegraphics[width=0.85\textwidth]{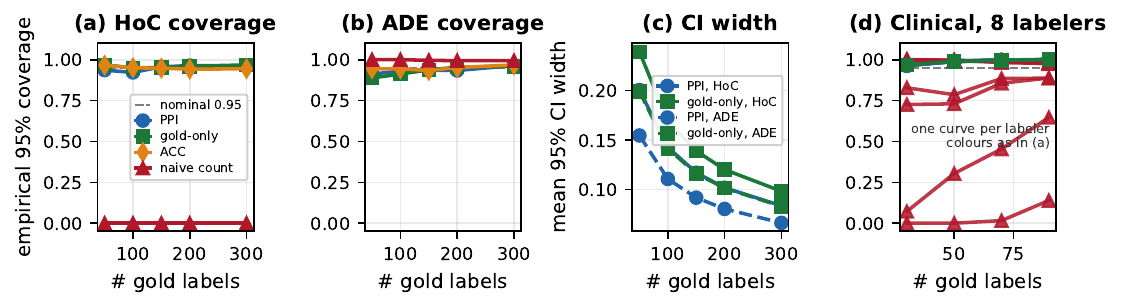}
	\caption{Coverage validation. (a,b)~On HoC and ADE (truth known) PPI intervals (blue)
		attain near-nominal $0.95$ coverage of the true corpus rate, as do gold-only (green) and
		the \acc\ bootstrap interval (orange); naive counting (red) is at $0$ on HoC, where the
		classifier is biased, and covers on ADE only because the classifier happens to be
		unbiased. (c)~PPI intervals are narrower than gold-only at every $n_g$, by $16\%$ (HoC) and
		$21\%$ (ADE) on average. (d)~Measured coverage on the clinical labels for every zero-shot labeler: treating
		the $123$ physician labels as a finite population, re-drawing the gold set
		representatively, and applying the finite-population correction, PPI (blue, one curve per labeler)
		is near nominal for every labeler and gold-only (green) is valid, while naive counting (red) covers only for the
		labelers that happen to be nearly unbiased on this population
		(Sec.~\ref{sec:exp-clincov}).}
	\label{fig:cov}
\end{figure*}

On each benchmark, where $\theta^\star$ is known, we draw a random gold set of size $n_g$, treat
the rest as unlabeled, and compare $95\%$ intervals from four estimators: naive counting of hard
pseudo-labels; Adjusted Classify-and-Count (\acc)~\cite{forman2008quantifying},
$(\hat\theta_{\mathrm{naive}}-\mathrm{FPR})/(\mathrm{TPR}-\mathrm{FPR})$ with rates measured on the
gold draw and a $200$-resample bootstrap interval; the classical gold-only interval; and power-tuned PPI (PPI++), reported as PPI in Table~\ref{tab:cov} and Fig.~\ref{fig:cov}. We repeat over $500$ random draws and measure empirical coverage and mean width
(Table~\ref{tab:cov}, Fig.~\ref{fig:cov}(a--c)).

On HoC, the fixed classifier has accuracy $0.805$ and a $-4.7$-point bias, enough that its narrow naive interval never covers the truth. PPI attains $0.92$--$0.96$ coverage and is $15$--$16\%$
narrower than the gold-only interval at every $n_g$. \acc\ is also valid ($0.94$--$0.97$) but, dividing by an estimated
$\mathrm{TPR}-\mathrm{FPR}$ and discarding the continuous score, is $3.0\times$ wider than PPI and
wider than gold-only at every $n_g$. On ADE that classifier is more accurate ($0.883$) and almost unbiased ($-0.7$ points), so its
naive interval covers ($0.99$--$1.00$), though only by chance. PPI
attains $0.91$--$0.96$ coverage, $20$--$22\%$ narrower than gold-only and $2.5\times$
tighter than \acc; its mild under-coverage at $n_g{=}50$ ($0.91$) is the usual small-sample
behavior at prevalence $0.16$ ($\sim\!8$ positives) and shrinks with $n_g$. Platt calibration reduces
ECE from $0.063$ to $0.033$ (HoC) and $0.071$ to $0.042$ (ADE).

\paragraph{Benchmarks with the LLM as the predictor}
The clinical pipeline is driven by an LLM, so we repeat both benchmark studies with our zero-shot
labeler (Table~\ref{tab:cov}, lower blocks). It is accurate on ADE (accuracy $0.884$, AUROC
$0.932$) and mediocre on HoC ($0.746$, $0.736$), and biased on both ($+2.9$ and $-7.2$ points, respectively).
Naive LLM-counting then attains $0.00$ coverage on both
benchmarks at every label budget, whereas PPI attains $0.91$--$0.96$.
Notably, even the $+2.9$-point bias on ADE suffices to destroy naive coverage:
the naive interval shrinks with the pool while its center does not move. The
width benefit of PPI varies with predictor quality, as reported in the lower
blocks of Table~\ref{tab:cov}.

\begin{table}[t]
	\caption{Empirical coverage and mean width of $95\%$ confidence intervals on the truth-known benchmarks HoC and ADE.
PPI++ has near-nominal empirical coverage and the shortest mean intervals among the compared methods.
}
	\label{tab:cov}
	\centering\footnotesize
	\setlength{\tabcolsep}{2.8pt}
	\begin{tabular}{cccccccc}
		\toprule
		& \multicolumn{4}{c}{Coverage} & \multicolumn{3}{c}{Width} \\
		\cmidrule(lr){2-5}\cmidrule(lr){6-8}
		$n_g$ & naive & \acc & gold-only & PPI & \acc & gold-only & PPI \\
		\midrule
		\multicolumn{8}{l}{\emph{HoC} (bias $-4.7$\,pts)}\\
		50 & 0.000 & 0.966 & 0.968 & 0.936 & 0.652 & 0.239 & \textbf{0.201} \\
		100 & 0.000 & 0.950 & 0.950 & 0.922 & 0.463 & 0.169 & \textbf{0.143} \\
		200 & 0.000 & 0.942 & 0.960 & 0.964 & 0.284 & 0.120 & \textbf{0.102} \\
		300 & 0.000 & 0.944 & 0.968 & 0.960 & 0.217 & 0.098 & \textbf{0.084} \\
		\midrule
		\multicolumn{8}{l}{\emph{ADE} (bias $-0.7$\,pts)}\\
		50 & 1.000 & 0.944 & 0.888 & 0.912 & 0.449 & 0.199 & \textbf{0.155} \\
		100 & 1.000 & 0.944 & 0.912 & 0.930 & 0.307 & 0.141 & \textbf{0.111} \\
		200 & 0.994 & 0.952 & 0.954 & 0.934 & 0.181 & 0.101 & \textbf{0.080} \\
		300 & 0.994 & 0.968 & 0.960 & 0.964 & 0.144 & 0.083 & \textbf{0.066} \\
		\midrule
		\multicolumn{8}{l}{\emph{HoC}, zero-shot LLM predictor (bias $-7.2$\,pts)}\\
		50 & 0.000 & 0.956 & 0.958 & 0.948 & 0.780 & 0.238 & \textbf{0.223} \\
		100 & 0.000 & 0.956 & 0.946 & 0.938 & 0.696 & 0.169 & \textbf{0.160} \\
		300 & 0.000 & 0.918 & 0.950 & 0.964 & 0.451 & 0.098 & \textbf{0.093} \\
		\midrule
		\multicolumn{8}{l}{\emph{ADE}, zero-shot LLM predictor (bias $+2.9$\,pts)}\\
		50 & 0.000 & 0.928 & 0.900 & 0.908 & 0.407 & 0.200 & \textbf{0.152} \\
		100 & 0.000 & 0.922 & 0.928 & 0.914 & 0.249 & 0.142 & \textbf{0.108} \\
		300 & 0.000 & 0.922 & 0.952 & 0.956 & 0.120 & 0.082 & \textbf{0.064} \\
		\bottomrule
	\end{tabular}
\end{table}

\subsection{Measured coverage on clinical labels}
\label{sec:exp-clincov}
To evaluate coverage on clinical text, we treat the $123$ physician labels as a finite population
($\theta^\star{=}0.423$), draw a representative gold subset of size
$n_g\in\{30,50,70,90\}$, and over
$1{,}000$ draws measure empirical $95\%$ coverage.
Table~\ref{tab:clincov} reports the result for every zero-shot labeler at $n_g{=}50$ and
Fig.~\ref{fig:cov}(d) across $n_g$. The labelers' biases span $-8.1$ to $+24.4$ points on
this population, which provides a controlled test of both error regimes. Naive counting uses no labels, so its interval is fixed and
covers exactly when the bias is below the binomial half-width ($8.7$ points at $N{=}123$):
it covers for the $6$ labelers with bias at most $8.1$ points and fails outright for the
$2$ with bias at least $13.8$ points. PPI attains
$0.934$--$0.953$ coverage for every labeler at $n_g{=}50$ ($0.92$--$0.96$
across $n_g$) and gold-only $0.94$--$0.95$; PPI is tighter than gold-only for every
labeler and every $n_g$, by $12\%$ on average.
Under this representative finite-population design, PPI remains
near nominal across all evaluated labeler error profiles.%

\begin{table}[t]
	\caption{Measured $95\%$ coverage and mean width on the clinical labels ($n_g{=}50$, $1{,}000$ draws).
		PPI is near nominal for all eight labelers and tighter than
		gold-only throughout. \emph{Bias}: labeler positive rate minus true rate (points).
		$^\dagger$Frozen labels from an earlier Qwen3-14B run (4-bit inference, hard labels) that could not be reproduced exactly; retained as a high-bias stress-test labeler.}
	\label{tab:clincov}
	\centering\footnotesize
	\setlength{\tabcolsep}{1.6pt}
	\begin{tabular}{lcccccc}
		\toprule
		& & \multicolumn{3}{c}{Coverage} & \multicolumn{2}{c}{Width} \\
		\cmidrule(lr){3-5}\cmidrule(lr){6-7}
		Labeler & bias & naive & gold-only & PPI & gold-only & PPI \\
		\midrule
		Qwen3.8-27B & $-7.3$ & 1.000 & 0.951 & 0.947 & 0.212 & \textbf{0.195} \\
		Qwen3-14B & $+1.6$ & 1.000 & 0.951 & 0.934 & 0.212 & \textbf{0.181} \\
		Qwen3-14B 4-bit & $-0.8$ & 1.000 & 0.951 & 0.939 & 0.212 & \textbf{0.188} \\
		Llama-3.1-8B & $+2.4$ & 1.000 & 0.951 & 0.939 & 0.212 & \textbf{0.187} \\
		Qwen3-30B-A3B & $-8.1$ & 1.000 & 0.951 & 0.939 & 0.212 & \textbf{0.190} \\
		Qwen3-32B & $+13.8$ & 0.000 & 0.951 & 0.945 & 0.212 & \textbf{0.179} \\
		Qwen2.5-72B (AWQ) & $-1.6$ & 1.000 & 0.951 & 0.953 & 0.212 & \textbf{0.193} \\
		Qwen3-14B$^\dagger$ & $+24.4$ & 0.000 & 0.951 & 0.940 & 0.212 & \textbf{0.178} \\
		\bottomrule
	\end{tabular}
\end{table}

\subsection{Ablation: robustness of the coverage result}
\label{sec:exp-robust}
On HoC ($n_g{=}150$, $500$ draws), PPI coverage remains near nominal
across the evaluated pseudo-label, power-tuning, calibration, and screening
configurations (Table~\ref{tab:rob}). Whether the pseudo-labels are fed as hard $\{0,1\}$ decisions or Platt-calibrated
probabilities, coverage stays near nominal ($0.95$--$0.97$) and width changes by under one
point, with calibration giving the tightest interval. Across the power-tuning parameter, from
$\lambda{=}0$ (gold-only) through $\lambda{=}1$ to the variance-minimizing \texttt{auto} (PPI++),
coverage remains $0.93$--$0.97$, and \texttt{auto} matches the tightest width. Finally, we apply the screen to HoC as on Long COVID: a recall-first threshold on the classifier
score, chosen on the disjoint held-out split to keep $99\%$ of positives, keeps $3{,}934$ of
$5{,}345$ sentences (retaining $98.2\%$ of positives) and changes the estimand to the screened
pool's rate ($0.339$). Coverage of that estimand stays near nominal with the screen
($0.94$--$0.95$), as it does without it ($0.97$), with or without calibration.%

\begin{table}[t]
	\caption{Robustness of coverage on HoC ($n_g{=}150$, $500$ draws).} %
	\label{tab:rob}
	\centering\small
	\begin{tabular}{lcc}
		\toprule
		Variant & Coverage & Width \\
		\midrule
		pseudo-label: hard $\{0,1\}$ & 0.946 & 0.123 \\
		pseudo-label: calibrated prob & 0.966 & 0.117 \\
		\midrule
		$\lambda{=}0$ (gold-only) & 0.934 & 0.139 \\
		$\lambda{=}1$ & 0.972 & 0.118 \\
		$\lambda{=}$\texttt{auto} (PPI++) & 0.966 & 0.117 \\
		\midrule
		screen on, calibration off & 0.948 & 0.136 \\
		screen on, calibration on & 0.944 & 0.134 \\
		\bottomrule
	\end{tabular}
\end{table}
\begin{table*}[t]
	\caption{Treatment and adverse-outcome associations ($551$ Long COVID case reports): the $8$ highest-lift of $45$ adverse pairs under the leakage-controlled stratification. $n_t$: reports mentioning the treatment; lift, sev.\ lift: co-occurrence and severity enrichment; rates are adverse-outcome rates per severity stratum with $95\%$ Wilson intervals and stratum size. These are unrectified LLM-extracted counts, not coverage-valid estimates. No pair survives Benjamini--Hochberg control at $q{=}0.10$ under the leakage-controlled baseline stratification.}%
\label{tab:e4}
\centering\small
\setlength{\tabcolsep}{3.6pt}
\begin{tabular}{lccccc}
	\toprule
	Treatment & $n_t$ & lift & sev.\ lift & sev.\ rate [95\% CI] ($n$) & non-sev.\ rate [95\% CI] ($n$) \\
	\midrule
	warfarin & 8 & 2.18 & 1.04 & 1.00 [0.51,1.00] (4) & 0.75 [0.30,0.95] (4)    \\
	piperacillin/tazobactam & 10 & 1.99 & 1.25 & 0.83 [0.44,0.97] (6) & 0.75 [0.30,0.95] (4)  \\
	broad-spectrum antibiotics & 14 & 1.96 & 1.34 & 0.67 [0.35,0.88] (9) & 1.00 [0.57,1.00] (5)   \\
	LMW heparin & 11 & 1.81 & 1.14 & 1.00 [0.61,1.00] (6) & 0.40 [0.12,0.77] (5)    \\
	atorvastatin & 11 & 1.81 & 1.14 & 0.67 [0.30,0.90] (6) & 0.80 [0.38,0.96] (5)   \\
	mechanical ventilation & 31 & 1.77 & 1.08 & 0.75 [0.51,0.90] (16) & 0.67 [0.42,0.85] (15)    \\
	vancomycin & 24 & 1.77 & 1.04 & 0.67 [0.39,0.86] (12) & 0.75 [0.47,0.91] (12)    \\
	meropenem & 17 & 1.76 & 1.23 & 0.70 [0.40,0.89] (10) & 0.71 [0.36,0.92] (7)   \\
	\bottomrule
\end{tabular}
\end{table*}
\paragraph{When the assumption is violated}
The guarantee can break in two ways, and we probe both on HoC. \emph{Predictor fit on the
	labels.} If the predictor is trained or calibrated on the ground-truth labels used for
estimation, its in-sample predictions are over-optimistic and naive PPI under-covers ($0.86$,
width $0.099$); cross-prediction-powered inference~\cite{zrnic2024crossppi} with $K{=}5$
out-of-fold predictions restores nominal coverage ($0.95$) at width $0.120$. This is the regime of our clinical deployment, which is why we cross-fit there. \emph{Non-representative ground truth.} Oversampling positives into the gold set, so its
positive rate climbs from the true $0.254$ to $0.35$ and $0.45$, drops PPI coverage from $1.00$
(stratified draws with a fixed positive count) to $0.52$ and then to $0$ (point estimate
$0.25{\to}0.32{\to}0.39$); gold-only coverage collapses faster still. Representativeness is
necessary for either estimator.%

\subsection{Choosing the retrieval operating point}
\label{sec:exp-retrieval}
Fig.~\ref{fig:retrieval} reports the precision/recall trade-off and the single fixed operating
point. The screen is a union
on the raw pool: a document is kept if the embedding similarity clears $\tau$ or
any regex cue matches (Alg.~\ref{alg:pipe}), so the regex cues (alone recovering only $65\%$
of gold positives at $48\%$ precision) can only add candidates. At $\tau{=}0.40$ the
embedding keeps $2{,}281$ of the $3{,}066$ pool documents, the regex cues $679$, and the union
$2{,}383$, pruning $22.3\%$ of the raw pool while retaining every gold positive. Two caveats apply. First, $\tau$ is selected on $\mathcal{L}$ and its recall measured on
the same $52$ positives, so ``retains every gold positive'' holds only by construction on
	$\mathcal{L}$; we therefore report the pruning fraction as the substantive screen result. Second,
because we score the full pool for every reported estimate, the screen enters no coverage or
prevalence number; it is a deployment-time lever, and Sec.~\ref{sec:exp-robust} shows
that coverage survives it. The Qwen3-Reranker then sharpens the ranking of the retained documents for labeling order (AUPRC
$0.655{\to}0.679$; at fixed $80\%$ precision, recall rises $0.04{\to}0.27$).

\subsection{Treatment--outcome associations: where the method stops}
\label{sec:exp-assoc}
\paragraph{The rectifier does not transfer}
PPI's rectifier~\eqref{eq:ppi} averages $y_j-f(x_j)$ over gold-labeled samples, so it corrects a
statistic only when $y$ labels the variable the statistic is about. Our $123$ labels record Long
COVID status; the association rates are functions of the extracted $T$ (treatment) and
$O$ (adverse outcome), which no expert has labeled here. A coverage-valid version needs a
representative expert-labeled sample of the extraction itself, from which PPI would
estimate $P(T{=}1)$, $P(O{=}1)$ and $P(T{=}1,O{=}1)$, with delta-method or influence-function
intervals for the derived conditional rates, differences and lift. We leave this extension to
future work.%

\paragraph{A stratification built from outcomes is circular}
From $551$ case reports we mine report-level co-occurrences for the $45$ treatments mentioned in
at least $8$ reports, scoring each pair by \emph{lift}, $P(t,o)/[P(t)P(o)]$ (base adverse rate
$0.401$), and splitting reports into severity strata. A natural severity proxy reads severity off the outcome text (ICU, ventilation, respiratory
failure, death). It leaks: $12$ of those $14$ markers also appear in the adverse-outcome lexicon,
so for the $22\%$ of reports whose severity is signaled by the outcome text $P(\text{adverse})$
is $1.00$ by construction. Controlling the leakage---defining severity from pre-treatment baseline
characteristics only, and not counting an outcome string that merely restates
the tested treatment---collapses the apparent signal: no pair survives
Benjamini--Hochberg control~\cite{benjamini1995controlling} at $q{=}0.10$ (adjusted $q{=}1.00$ for all $45$
pairs), against $5$ under the leaky outcome-derived stratification
(Table~\ref{tab:e4}).

\section{Conclusion}
We presented a label-efficient discovery methodology that turns a large noisy
medical corpus and $\sim\!100$ ground-truth labels into corpus-level statistics
with valid confidence intervals, by feeding calibrated, cross-fitted LLM
pseudo-labels into a prediction-powered estimator that is asymptotically never less
efficient than expert-only inference. It delivers measured near-nominal coverage on two public
benchmarks, where naive LLM-counting either fails entirely or succeeds only by
luck and quantification baselines are several times wider, and transfers under a
clearly stated representativeness assumption to a real biomedical corpus. Applied
to treatment--outcome mining, after leakage control, no treatment–outcome pair survives FDR correction.
So we report no confirmed pairs and leave coverage-valid association mining, which
requires expert labels on the extractions themselves, to future work. %

\section*{Code and Data Availability}
HoC and ADE are public benchmarks \cite{baker2016hoc,gurulingappa2012development}; the Long COVID case reports are drawn from the PubMed Central Open Access subset \cite{ncbi_pmc_aws}.
Code is available at \url{https://github.com/JingWang-RU/ICDM2026_Prediction-Powered-Corpus-Mining-Coverage-Valid-Statistics-from-Scarce-Labels}.

\section*{Acknowledgment}
This research was supported by
the NIH Intramural Research Program, National Library of Medicine. Jie Shen is supported by
the U.S. National Science Foundation under NSF-AF-2239376 (CAREER). The views expressed in
this manuscript are those of the authors and do not necessarily represent the views of the
National Library of Medicine, the National Institutes of Health, or the U.S. Department of
Health and Human Services.

\bibliographystyle{IEEEtran}
\bibliography{references}

\end{document}